\ifdefined\pdfminorversion
\fi
\documentclass[letterpaper,journal]{IEEEtran}
\usepackage{amsmath,amsfonts}
\usepackage{array}
\usepackage[caption=false,font=normalsize,labelfont=sf,textfont=sf]{subfig}
\usepackage{textcomp}
\usepackage{stfloats}
\usepackage{url}
\usepackage{verbatim}
\usepackage{graphicx}
\usepackage{cite}
\usepackage[ruled]{algorithm}
\usepackage{algorithmic}
\usepackage{booktabs}
\usepackage{tabularx}
\usepackage{makecell}
\usepackage[table]{xcolor}

\definecolor{tablerulegray}{gray}{0.76}
\newcommand{\tabletoprule}{\arrayrulecolor{black}\toprule}
\newcommand{\tablebottomrule}{\arrayrulecolor{black}\bottomrule}

\newcommand{\tablestd}[1]{%
    \thinspace{\mdseries\fontsize{6.4pt}{7.5pt}\selectfont
    \color{black!53}\textpm#1}}

\definecolor{tablecolor}{RGB}{255,230,180}
\definecolor{lightblue}{RGB}{220,235,250}

\newcommand{\singledd}[1]{{\footnotesize #1}}

\newcommand{\best}[1]{\cellcolor{lightblue}\textbf{#1}}
\newcommand{\besttext}[1]{{%
    \setlength{\fboxsep}{1.25pt}%
    \leavevmode\smash{\colorbox{lightblue}{\kern5.75pt\textbf{#1}\kern5.75pt}}}}
\newcolumntype{H}{>{\columncolor{white}[\dimexpr\tabcolsep-2pt\relax]\centering\arraybackslash}X}

\begin{document}

    \title{Beyond Temporal Compression: Accelerating Visuomotor Policy Execution through Multi-Timescale Coordination}

\author{Jiaying~Tang, Yuhui~Duan, Ning~Mei, Yuntian~Wang,
Chunzheng~Li, Zesheng~Jia, Jin~Wang, and Siao~Liu%
\thanks{Jiaying Tang and Yuhui Duan contributed equally to this work.}%
\thanks{Corresponding authors: Jin Wang and Siao Liu.}%
\thanks{Jiaying Tang, Yuhui Duan, Chunzheng Li, Zesheng Jia,
Jin Wang, and Siao Liu are with the School of Future Science and Engineering,
Soochow University, Suzhou 215222, China
(e-mail: jytang0922@stu.suda.edu.cn, 20245258036@stu.suda.edu.cn,
20264058006@stu.suda.edu.cn, 15967564051@163.com,
ustc\_wangjin@hotmail.com, saliu@suda.edu.cn).}%
\thanks{Ning Mei is with Sichuan Chuanfa Yisheng Intelligent Technology
Investment Co., Ltd., Chengdu, China (e-mail: 1070263024@qq.com).}%
\thanks{Yuntian Wang is with The Chinese University of Hong Kong, Shenzhen,
Shenzhen, China (e-mail: yuntianwang@link.cuhk.edu.cn).}%
}

\maketitle
\suppressfloats[t]

\begin{abstract}
Visuomotor policies learned from expert demonstrations often inherit the slow execution pace of human teleoperation. Temporal downsampling provides a straightforward way to shorten demonstration sequences, but removes intermediate action targets essential for precise manipulation. Instead, retaining both original and downsampled demonstrations provides complementary fine- and coarse-timescale supervision. However, similar observations across the two sources can be associated with different action targets, creating competing optimization objectives when training a shared policy. To address this challenge, we propose Multi-Timescale Coordination (MTC), a training-time execution-acceleration framework for visuomotor policy learning. Specifically, MTC employs Accelerated Demonstration Filtering to identify reliable downsampled trajectories through optimal-transport-based deviation assessment, and Competing Objective Coordination to adaptively balance the two imitation objectives through Nash bargaining. By coordinating demonstration quality and optimization objectives, MTC enables policies to learn shorter execution horizons while retaining fine-grained manipulation supervision. Extensive experiments across nine static simulation tasks demonstrate $1.62\times$ and $1.45\times$ control-step speedups for ACT and Diffusion Policy, respectively, with improvements of 9.5 and 14.1 percentage points in mean success rates. Further evaluations on dynamic simulation and six real-world tasks on two platforms show the effectiveness of the MTC, achieving an 8\% improvement in real-world mean success rates and an 18.5\% reduction in control steps across three tasks with step-count measurements.
\end{abstract}



\begin{figure}[t]
    \centering
    \includegraphics[width=\columnwidth]{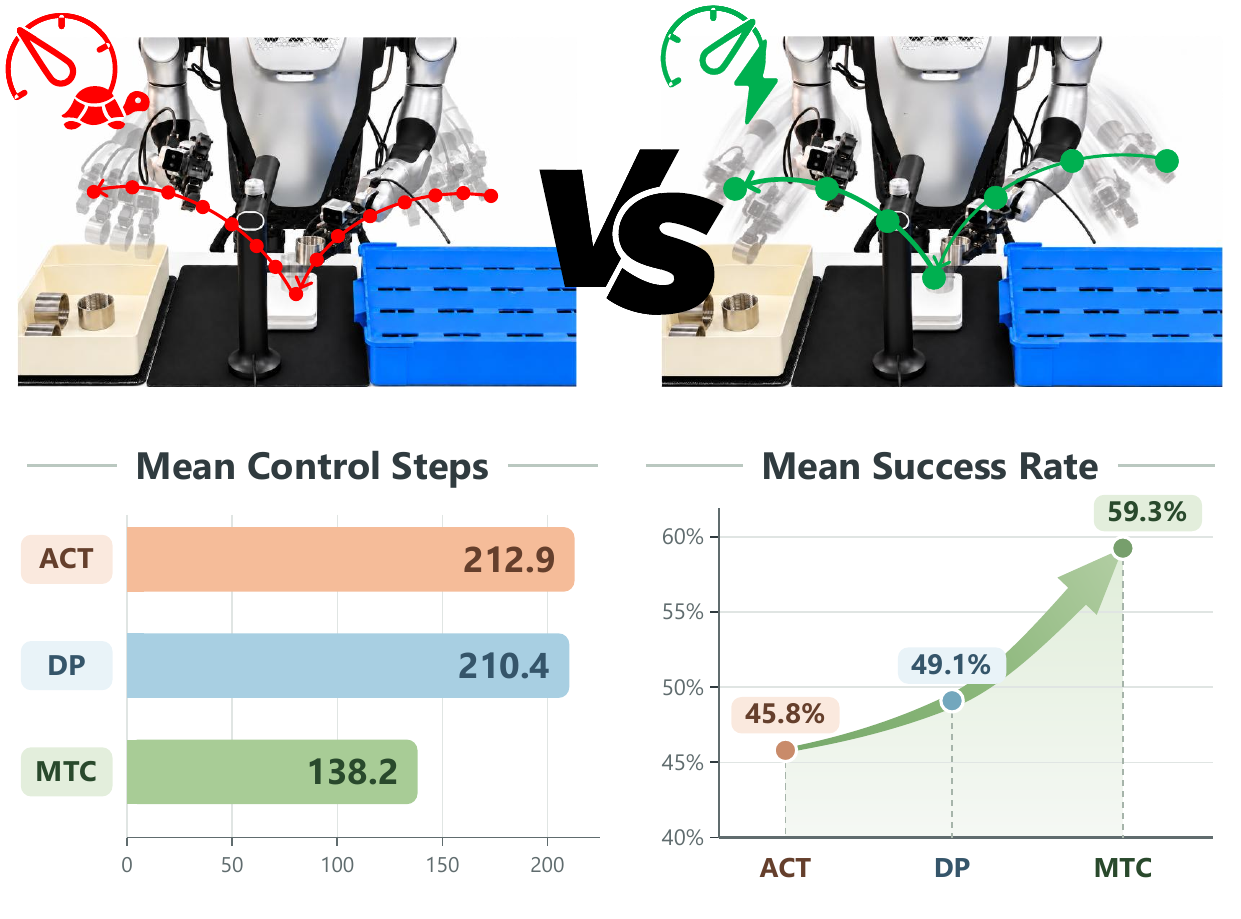}\par
    \setlength{\abovecaptionskip}{3pt}
    \nointerlineskip
    \caption{\textbf{Execution efficiency of Multi-Timescale Coordination (MTC).} Across nine static tasks in RoboTwin and ManiSkill, MTC reduces mean control steps from 211.7 to 138.2 and raises mean success from 47.44\% to 59.28\%, a gain of 11.8 percentage points.}
    \label{fig:graphical_abstract}
\end{figure}
\vspace{-10pt}

\section{Introduction}

With the rapid development of consumer electronics, home and service robots have emerged as important applications of embodied intelligence, creating a growing demand for reliable manipulation capabilities~\cite{wu2025consumerrobotics,gui2025graspbalance,liu2024diffskill,liu2025improving}. Visuomotor imitation learning provides an effective approach to acquiring robotic manipulation skills from human demonstrations~\cite{wang2026arp,wang2026cmap,chi2023diffusion,zhao2023aloha}. However, policies trained from human demonstrations often inherit the slow execution pace of the demonstrated motions, including cautious movements and redundant pauses. At a fixed control frequency, these behaviors result in excessive control steps and prolonged execution time, limiting the responsiveness of robotic systems. This raises an important question: \textit{how can imitation-based policies execute faster without compromising manipulation precision for complex manipulation tasks?}

A straightforward approach to accelerating policy execution is temporal downsampling, which reduces the number of observation--action pairs in demonstration sequences~\cite{kim2026espada}. By removing intermediate action targets, downsampled demonstrations encourage policies to complete tasks with fewer control steps. Existing approaches have explored demonstration-side acceleration, such as entropy-guided resampling in DemoSpeedup~\cite{guo2025demospeedup}, as well as faster-than-demonstration execution at deployment, as investigated in SAIL~\cite{arachchige2025sail}. However, temporal downsampling inevitably removes part of the original action supervision. While sparse action targets can adequately represent free-space movements, contact-rich manipulation requires fine-grained adjustments for accurate alignment, grasping, and object transfer~\cite{belkhale2023hydra,wang2026arp,zhao2023aloha}. More aggressive temporal downsampling can substantially degrade policy performance, particularly in precision-demanding tasks~\cite{ramirezsanchez2026volt}. Therefore, reducing demonstration length alone is insufficient to achieve reliable policy acceleration.

These limitations suggest that original and downsampled demonstrations should be treated as complementary sources of supervision rather than alternatives. Original demonstrations preserve dense action targets for precise manipulation, whereas downsampled demonstrations provide coarse temporal supervision that encourages more efficient execution. This distinction is particularly important in manipulation tasks, where different stages of an execution trajectory have different temporal requirements. Free-space movements can often be represented by sparse waypoints, while contact-rich interactions require dense action sequences to capture subtle motion adjustments, as explored in hybrid-action formulations such as HYDRA~\cite{belkhale2023hydra}. Accordingly, we retain original demonstrations alongside their downsampled counterparts to train a shared policy. This formulation enables the policy to learn shorter execution trajectories while preserving the intermediate action targets required for precise manipulation.

However, jointly training a shared policy on these two complementary sources poses a significant challenge. Temporal downsampling removes intermediate transitions and alters the correspondence between visual observations and corresponding actions. Consequently, similar observations across the two sources can be associated with different training targets, leading to conflicting gradients when optimizing shared policy parameters. A fixed weighted combination of the two imitation losses cannot adequately accommodate their varying gradient magnitudes and directions during training phase. Therefore, we argue that effective multi-timescale imitation learning requires addressing two problems: \textbf{first}, selecting accelerated demonstrations that preserve essential trajectory information; \textbf{second}, adaptively coordinating the competing optimization objectives induced by different temporal resolutions.

To address these issues, we propose \textbf{Multi-Timescale Coordination (MTC)}, an execution-acceleration framework for imitation-learned visuomotor policies. MTC jointly utilizes original and downsampled demonstrations to improve execution efficiency while preserving fine-grained manipulation supervision. Specifically, MTC consists of two components: \textbf{Accelerated Demonstration Filtering (ADF)} and \textbf{Competing Objective Coordination (COC)}. ADF evaluates the deviation between each downsampled trajectory and its original counterpart using optimal transport over state--action features and normalized temporal information. A task-specific quantile threshold is then applied to filter accelerated demonstrations with excessive deviations. Furthermore, COC formulates the original and accelerated imitation losses as competing objectives and employs Nash-bargaining-based adaptive weights to coordinate their gradients during policy optimization. By combining trajectory-level filtering with adaptive gradient coordination, MTC enables a shared policy to effectively learn from complementary temporal supervision without modifying the underlying policy architecture or inference pipeline.

We evaluate MTC across nine static simulation tasks, two dynamic simulation tasks, and six real-world manipulation tasks. Fig.~\ref{fig:graphical_abstract} shows the resulting control-step counts and success rates on the static benchmarks. Specifically, MTC achieves control-step speedups of 1.62$\times$ for ACT and 1.45$\times$ for Diffusion Policy, while improving their mean success rates by 9.5 and 14.1 percentage points, respectively. On two dynamic simulation tasks, MTC achieves speedups of 1.60$\times$ and 1.82$\times$, accompanied by improvements in task success. Furthermore, real-world evaluations across six manipulation tasks demonstrate an 8-percentage-point improvement in mean success rate. For the three tasks with control-step measurements, MTC reduces the mean number of execution steps by 18.5\%. These results demonstrate the effectiveness of multi-timescale coordination in improving execution efficiency while maintaining and enhancing manipulation performance. The main contributions of this work are summarized as follows:

\begin{itemize}
    \item We formulate policy execution acceleration as a shared-parameter optimization problem involving original and downsampled demonstrations. By exploiting their complementary temporal supervision, the proposed framework improves execution efficiency while preserving fine-grained manipulation capabilities.

    \item We propose Accelerated Demonstration Filtering to identify reliable accelerated trajectories through optimal-transport-based trajectory assessment, and Competing Objective Coordination to adaptively balance competing imitation objectives using Nash bargaining.

    \item  We integrate MTC with ACT and Diffusion Policy and evaluate its effectiveness across static and dynamic simulation benchmarks as well as real-world robotic manipulation tasks, demonstrating improvements in both control-step efficiency and task success.
\end{itemize}

The remainder of this paper is organized as follows. Section II reviews related work. Section III presents the proposed MTC framework. Section IV reports the experimental results and analysis. Section V concludes the proposed method.

\section{Related Work}
\label{sec:related}
\subsection{Visuomotor Imitation Learning Policies}
Visuomotor imitation learning has improved the prediction of coherent action sequences from visual observations. ACT~\cite{zhao2023aloha} predicts action chunks and combines overlapping predictions to stabilize fine-grained bimanual control. Diffusion Policy~\cite{chi2023diffusion} models conditional action distributions through iterative denoising. Transformer- and 3D- representation-based policies, such as PerAct, RVT, and 3D Diffusion Policy, further strengthen spatial reasoning and
cross-task generalization across manipulation benchmarks~\cite{shridhar2023peract,goyal2023rvt,ze2024dp3}. For longer tasks, MimicPlay learns latent plans from human play, and Stabilize to Act assigns separate manipulation and stabilization roles to the two arms~\cite{wang2023mimicplay,grannen2023stabilize}. Recent studies also refine action representations, expand real-robot evaluation, and examine the value of additional camera views~\cite{wang2026arp,wang2026ugr,jin2026umibench,duan2026headview}.

Deployment on resource-constrained robots makes inference cost a practical concern. HomeRobot~\cite{yenamandra2023homerobot} runs low-level control on the robot and offloads perception and planning to a GPU workstation. Consistency Policy~\cite{prasad2024consistency} uses distillation to reduce the cost of diffusion-based action generation. Related work studies efficient visual planning, robustness after policy quantization, and selective action refinement~\cite{li2026scopewm,ruan2026pivotq,wang2026cmap}. Inference latency measures the time needed to generate actions. MTC targets the number of control steps needed to complete the task at a fixed rate.

\subsection{Demonstration Processing and Data-Centric Improvement}
Data-centric approaches expand the demonstrations available for imitation learning. Open X-Embodiment~\cite{openx2024rtx} pools trajectories across robot platforms. MimicGen~\cite{mandlekar2023mimicgen} synthesizes trajectories by adapting and recombining segments of human demonstrations. CyberDemo~\cite{wang2024cyberdemo} augments simulated demonstrations for transfer to real-world dexterous manipulation. RoboCasa~\cite{nasiriany2024robocasa} scales demonstration generation for household tasks in simulation, and DemoGen~\cite{xue2025demogen} adapts a single demonstration per task to new object configurations.

Demonstration processing can also change which actions a policy learns to predict. Jin et al.~\cite{jin2023sparsedemonstrations} learn control objectives from sparsely demonstrated keyframes, and Wen et al.~\cite{wen2021keyframe} emphasize frames where expert actions change. Automatic Waypoint Extraction derives a compact sequence of waypoints, and HYDRA uses sparse waypoints together with dense actions for fine control~\cite{shi2023waypoint,belkhale2023hydra}. SPHINX~\cite{sundaresan2025sphinx} predicts long-range waypoints relative to salient points and switches to dense actions for precise manipulation. DemoSpeedup~\cite{guo2025demospeedup} compresses trajectory segments at rates determined by action entropy. ESPADA~\cite{kim2026espada} and VOLT~\cite{ramirezsanchez2026volt} use semantic cues to identify segments that can be accelerated while retaining temporal detail where precision matters. Joint training with the original demonstrations adds a trajectory-level choice. MTC scores the deviation of each downsampled candidate from its source to determine which candidates to retain.

\begin{figure*}[!t]
    \centering
    \includegraphics[width=\textwidth]{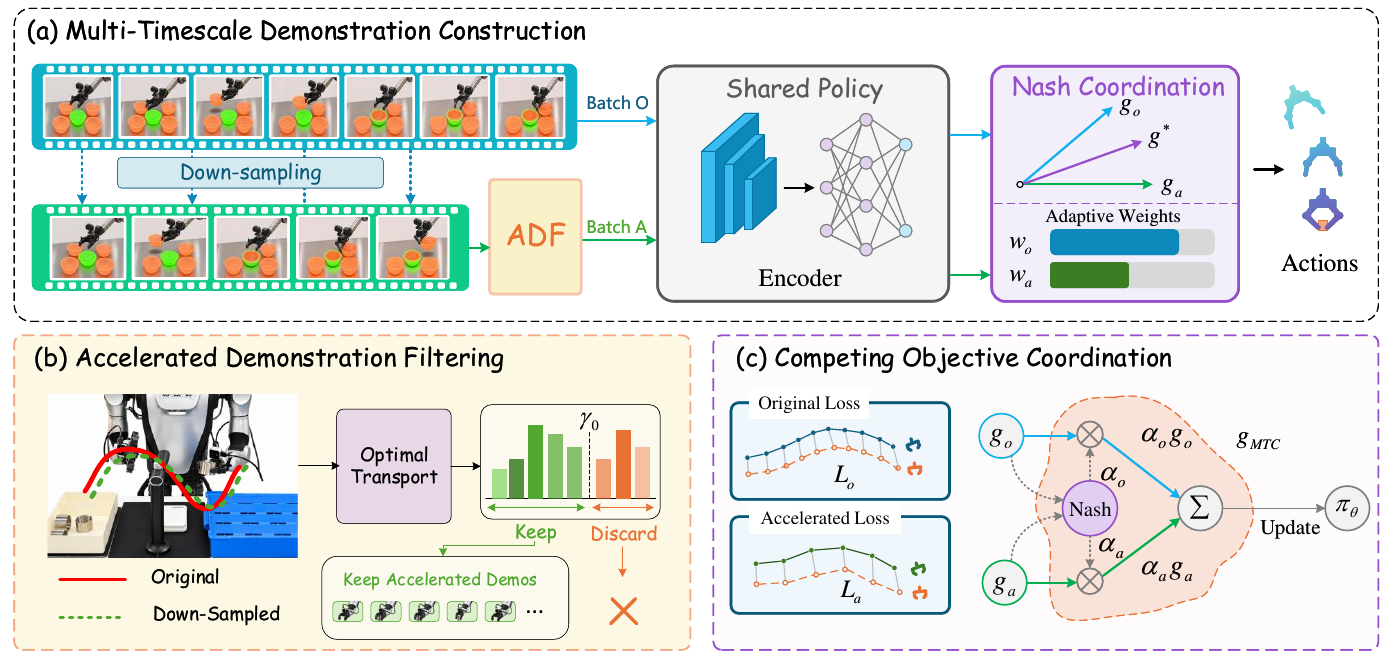}
    \vspace{-15pt}
    \caption{\textbf{Overview of Multi-Timescale Coordination (MTC).} \textbf{(a)} A shared policy learns from original and temporally downsampled demonstrations. \textbf{(b)} ADF scores each downsampled trajectory against its source using optimal transport and retains candidates at or below the threshold. \textbf{(c)} COC uses Nash weights to combine the two imitation gradients into a shared policy update.}
    \label{fig:mtc_overview}
    \vspace{-8pt}
\end{figure*}

\subsection{Acceleration of Policy Execution}
Deployment-side methods can shorten execution by changing how predicted actions are used. Proleptic Temporal Ensemble~\cite{park2025pte} advances execution by ensembling actions predicted for future time steps. Real-Time Chunking (RTC)~\cite{black2025rtc} reduces waiting between chunks by predicting the next chunk during execution and conditioning it on actions already committed. Figure AI's technical report on Helix describes resampling action chunks to shorter sequences and executing them at the original control rate~\cite{figure2025helix}. However, at more aggressive speed settings, effective throughput falls as imprecise motions lead to more frequent resets. At higher execution speeds, changes in tracking errors and robot dynamics can expose a policy to observations that are poorly represented in its training data. SAIL~\cite{arachchige2025sail} addresses this problem by training the policy to predict reached poses and combining adaptive speed modulation with high-fidelity tracking at deployment. It identifies critical actions from motion complexity or gripper events and applies less acceleration during phases such as alignment and grasping. Skuric et al.~\cite{skuric2026online} update task-space trajectory timing online using the robot's current motion limits. RACE~\cite{kim2026race} trains the policy to predict desired states, then retimes the predicted chunks within the robot's physical limits and selects a chunk compatible with its current state. MTC shapes execution pace during training. Its adaptive weighting determines how gradients from original and downsampled supervision contribute to the same policy update.

\section{Method}
\label{sec:method}

MTC trains a single visuomotor policy from original and downsampled demonstrations. We formulate the two imitation objectives and describe how MTC scores accelerated trajectories and coordinates both loss gradients.

\subsection{Problem Formulation}
\label{subsec:problem_formulation}
Let $\mathcal D=\{\tau_j\}_{j=1}^{N}$ be the set of original demonstrations for a manipulation task. Each demonstration has the form
\begin{equation}
\tau=\{(o_t,a_t)\}_{t=1}^{T}.
\label{eq:orig_traj}
\end{equation}
Here $T$ is the episode length, $o_t$ is the observation at step $t$, and $a_t$ is the corresponding demonstrated action. We seek a visuomotor policy $\pi_\theta$ that completes the task in fewer control steps while preserving task success. Original demonstrations provide fine-grained action targets. Temporally downsampled demonstrations provide supervision at a coarser resolution to encourage shorter execution horizons. If similar observations receive different action targets across the two sources, their gradients can point in different directions.

Let $\mathcal D_{\mathrm{acc}}$ denote the accelerated demonstrations used for training. We formulate training as a two-objective problem in which the same policy parameters $\theta$ are optimized for the original and accelerated imitation losses.
\begin{equation}
\begin{aligned}
L_o(\theta)&=\mathbb E_{(o,a)\sim\mathcal D}
 [\ell(\theta;o,a)],\\
L_a(\theta)&=\mathbb E_{(o,a)\sim\mathcal D_{\mathrm{acc}}}
 [\ell(\theta;o,a)].
\end{aligned}
\label{eq:two_losses}
\end{equation}
Here $\ell$ is the imitation loss of the base policy, and $(o,a)$ denotes training observations and action targets sampled from the corresponding episodes. The subscripts $o$ and $a$ denote original and accelerated supervision, respectively.

\subsection{Overview}
\label{subsec:method_overview}
Fig.~\ref{fig:mtc_overview} illustrates the MTC training pipeline. Original demonstrations are kept as one source of supervision, while temporal downsampling produces a second source from the same episodes. Section~\ref{subsec:ot} presents Accelerated Demonstration Filtering (ADF), an offline rule that uses optimal transport (OT) to score every candidate against its source trajectory and discard high-deviation candidates. Depending on the data selection setting, the accelerated dataset contains all candidates or the subset retained by ADF.
Section~\ref{subsec:moo} presents Competing Objective Coordination (COC). COC computes two loss gradients on the shared policy and combines them with Nash-based weights at every update. Algorithm~\ref{alg:mtc} summarizes data preparation, training, and inference.

\subsection{Accelerated Demonstration Filtering (ADF)}
\label{subsec:ot}
Temporal downsampling reduces the number of observations and action targets in a demonstration. It can also omit transitions needed for precise control. ADF assigns each accelerated trajectory a feature-distribution deviation score relative to its source trajectory and uses this score for data selection.

For an integer downsampling factor $s$, the accelerated candidate with regularly spaced observation--action pairs is
\begin{equation}
\tau^{(s)}=\{(o_{t_k},a_{t_k})\}_{k=1}^{\tilde T},\quad
t_k=1+(k-1)s,
\label{eq:downsample_traj}
\end{equation}
where $\tilde T=\lfloor(T-1)/s\rfloor+1$. Downsampling each source episode produces the paired candidate dataset $\mathcal D^{(s)}=\{\tau_j^{(s)}\}_{j=1}^{N}$. The static simulation experiments use $s=2$.

Let $q_t$ denote the joint state extracted from $o_t$. State and action coordinates are standardized before scoring to reduce differences in their units. The normalized time index is appended as a coordinate. The feature representation is
\begin{equation}
\tilde t=\frac{t-1}{T-1},\qquad
z_t=\phi(o_t,a_t)=[q_t;\ a_t;\ \lambda\tilde t],
\label{eq:feature_def}
\end{equation}
where $\lambda\ge0$ controls the contribution of time. Setting $\lambda=0$ removes the time coordinate. A positive value makes temporal displacement contribute to the matching cost. For the accelerated trajectory, we use
\begin{equation}
z^{(s)}_k=[q_{t_k};\ a_{t_k};\ \lambda\tilde t_k],\quad
\tilde t_k=\frac{t_k-1}{T-1}.
\label{eq:feature_def_ds}
\end{equation}
The point sets are compared using squared Euclidean costs,
\begin{equation}
C_{t,k}=\|z_t-z^{(s)}_k\|_2^2.
\label{eq:ot_cost}
\end{equation}
Let $\mu$ and $\nu$ assign uniform mass to the original and accelerated frames. The set $\Pi(\mu,\nu)$ contains nonnegative transport plans with these marginals. Entropy-regularized OT gives
\begin{equation}
\begin{aligned}
\pi^\star=\arg\min_{\pi\in\Pi(\mu,\nu)}\;&\langle\pi,C\rangle\\
&+\varepsilon\sum_{t,k}\pi_{t,k}(\log\pi_{t,k}-1).
\end{aligned}
\label{eq:sinkhorn_ot}
\end{equation}
We compute this plan with Sinkhorn iterations using $\varepsilon=10^{-2}$ \cite{cuturi2013sinkhorn} and define the deviation score as
\begin{equation}
d_{\mathrm{OT}}(\tau,\tau^{(s)})=\langle\pi^\star,C\rangle.
\label{eq:ot_distance}
\end{equation}
A larger score indicates greater feature-distribution deviation from the source trajectory. Transport matches are unconstrained in temporal order.

For a quantile-based selection rule, let $\rho\in(0,1]$ denote the target retention fraction. Given the scores of $N$ training episodes, define the task-specific filtering threshold as
\begin{equation}
\gamma_0=Q_\rho\!\left(\{d_{\mathrm{OT}}(\tau_j,\tau_j^{(s)})\}_{j=1}^{N}\right),
\label{eq:ot_quantile}
\end{equation}
where $Q_\rho$ is the empirical quantile. The threshold is computed separately for each task before training and then held fixed. The retained dataset of accelerated demonstrations is
\begin{equation}
\tilde{\mathcal{D}}^{(s)}=
\{\tau^{(s)}\in\mathcal D^{(s)}:d_{\mathrm{OT}}(\tau,\tau^{(s)})\le\gamma_0\}.
\label{eq:ot_filter}
\end{equation}

\begin{algorithm}[t]
\caption{MTC training and inference}
\label{alg:mtc}
\small
\begin{algorithmic}[1]
\REQUIRE Demonstrations $\mathcal D$, stride $s$, shared policy $\pi_\theta$
\STATE \textbf{Data preparation}
\STATE Downsample $\mathcal D$ via~(\ref{eq:downsample_traj}) and set $\mathcal D_{\mathrm{acc}}\gets\mathcal D^{(s)}$
\IF{ADF is enabled with retention fraction $\rho$}
    \STATE Score each candidate against its source via~(\ref{eq:ot_distance})
    \STATE Compute $\gamma_0$ via~(\ref{eq:ot_quantile})
    \STATE Set $\mathcal{D}_{\mathrm{acc}}\leftarrow\tilde{\mathcal{D}}^{(s)}$ via~(\ref{eq:ot_filter})
\ENDIF
\STATE \textbf{Training}
\FOR{each training iteration}
    \STATE Draw batches $B_o$ from $\mathcal D$ and $B_a$ from $\mathcal D_{\mathrm{acc}}$
    \STATE Evaluate $L_o$ on $B_o$ and $L_a$ on $B_a$ via~(\ref{eq:two_losses})
    \STATE $g_o\gets\nabla_\theta L_o,\quad g_a\gets\nabla_\theta L_a$
    \STATE Compute $\alpha_o$ and $\alpha_a$ via~(\ref{eq:nash_equilibrium})
    \STATE $g_{\mathrm{MTC}}\gets\alpha_o g_o+\alpha_a g_a$
    \STATE Update $\theta$ with $g_{\mathrm{MTC}}$ using the base optimizer
\ENDFOR
\STATE \textbf{Inference}
\WHILE{the rollout is active}
    \STATE Observe $o_t$ and update the policy input
    \STATE Predict and execute actions using the base policy $\pi_\theta$
\ENDWHILE
\end{algorithmic}
\end{algorithm}

\suppressfloats[t]
\begin{figure}[t]
    \centering
    \includegraphics[width=\columnwidth]{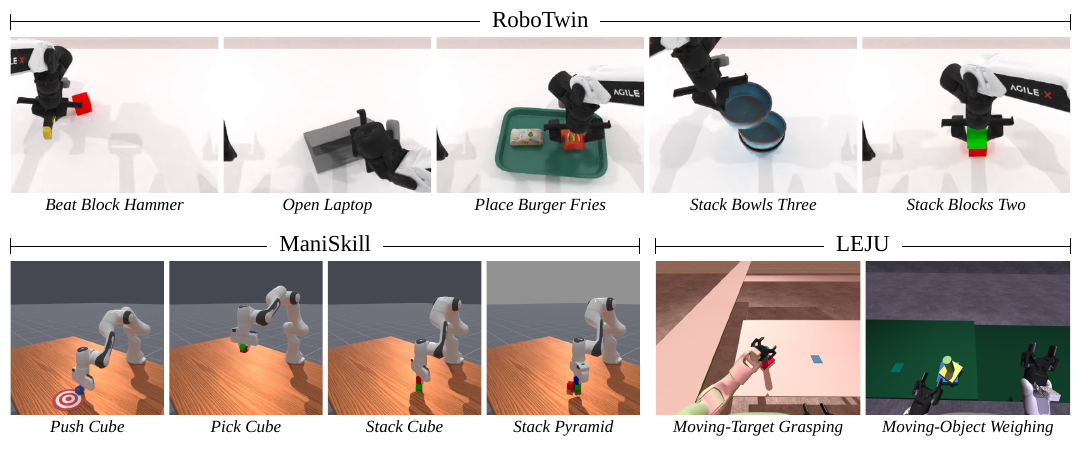}
    \vspace{-20pt}
    \caption{\textbf{Manipulation tasks in simulation.} We show five static tasks in RoboTwin, four in ManiSkill, and two dynamic tasks in the Leju simulator.}
    \label{fig:task_examples_sim}

    \par\vspace{10pt}
    \begingroup
    \makeatletter
    \def\@captype{table}
    \makeatother
    \footnotesize
    \setlength{\tabcolsep}{2.5pt}
    \renewcommand{\arraystretch}{1.12}
    \caption{\upshape\textbf{MTC parameter settings.} The application column specifies where each downsampling, filtering, and gradient-weighting setting is used.}
    \vspace{-6pt}
    \label{tab:mtc_settings}
    \centering
    \begin{tabularx}{\columnwidth}{@{}
        >{\raggedright\arraybackslash}p{.37\columnwidth}
        c
        >{\raggedright\arraybackslash}X@{}}
    \tabletoprule
    \textbf{Parameter} & \textbf{Setting} & \textbf{Application} \\
    \midrule
    Downsampling factor $s$ & $2$ & Static simulation \\
    \addlinespace[2pt]
    Sinkhorn regularization $\varepsilon$ & $10^{-2}$ & OT trajectory scoring \\
    \addlinespace[2pt]
    Temporal weight $\lambda$ & $1.0$ & OT scoring for Leju Moving-Object Weighing \\
    \addlinespace[2pt]
    ADF threshold $\gamma_0$ & Eq.~(\ref{eq:ot_quantile}) & Task-specific trajectory selection \\
    \addlinespace[2pt]
    Nash update interval $K_\alpha$ & 1 batch & COC gradient weighting \\
    \tablebottomrule
    \end{tabularx}
    \endgroup
    \vspace{-10pt}
\end{figure}

\subsection{Competing Objective Coordination (COC)}
\label{subsec:moo}
For the two imitation objectives in~(\ref{eq:two_losses}), COC computes the gradients with respect to the shared parameters
\begin{equation}
g_o=\nabla_\theta L_o,\qquad
g_a=\nabla_\theta L_a.
\label{eq:two_grads}
\end{equation}
The gradients can differ in direction and magnitude. COC adopts the Nash-MTL formulation to combine them \cite{navon2022bargaining}.

Let $\mathcal I=\{o,a\}$. For a tentative step $\theta-\eta d$, the first-order decrease of loss $i$ is $\eta g_i^\top d$. We use $u_i(d)=g_i^\top d$ as the bargaining utility and $d=0$ as the disagreement point, which represents no parameter update. When a direction with positive utility for both objectives exists, the Nash problem is
\begin{equation}
\begin{aligned}
g^\star=\arg\max_{\|d\|_2\le1}\;&\sum_{i\in\mathcal I}\log(g_i^\top d),\\
&g_i^\top d>0,\quad i\in\mathcal I.
\end{aligned}
\label{eq:nash_primal}
\end{equation}
The norm constraint fixes the scale for defining a direction. Maximizing the log sum is equivalent to maximizing the product of positive first-order gains in the two imitation objectives over the same feasible set.

Let $G=[g_o,g_a]$, $M=G^\top G$, and $\alpha=(\alpha_o,\alpha_a)^\top$. Under the positive-gain feasibility conditions, the stationarity conditions give a direction parallel to $G\alpha$. With the scaling convention used in Nash-MTL, the positive weights satisfy
\begin{equation}
M\alpha=\alpha^{-1},\qquad \alpha_i>0,
\label{eq:nash_equilibrium}
\end{equation}
where the reciprocal is element-wise. The unit-norm solution in~(\ref{eq:nash_primal}) is $g^\star=G\alpha/\|G\alpha\|_2$. Thus~(\ref{eq:nash_equilibrium}) determines the same bargaining direction up to scale.

The bars $w_o$ and $w_a$ in Fig.~\ref{fig:mtc_overview}(a) visualize the Nash weights $\alpha_o$ and $\alpha_a$ used in panel~(c). The training implementation recomputes $\alpha$ for every batch, corresponding to an update interval $K_\alpha=1$ training step. Treating the computed weights as fixed during gradient aggregation gives
\begin{equation}
L_{\mathrm{MTC}}=
\alpha_oL_o+
\alpha_aL_a,
\label{eq:nash_scalar}
\end{equation}
Its gradient is the weighted sum shown in Fig.~\ref{fig:mtc_overview}(c),
\begin{equation}
g_{\mathrm{MTC}}=\alpha_o g_o+\alpha_a g_a=G\alpha.
\label{eq:nash_update}
\end{equation}

The base policy's optimizer uses $g_{\mathrm{MTC}}=\nabla_\theta L_{\mathrm{MTC}}$ to update the shared parameters at each iteration.

\section{Experiments}
\label{sec:experiments}
\begin{table*}[t]
\footnotesize
\setlength{\tabcolsep}{2.7pt}
\setlength{\lightrulewidth}{0.38pt}
\setlength{\cmidrulewidth}{0.30pt}
\renewcommand{\arraystretch}{1.05}
\caption{\upshape\textbf{Main results in static simulation.} We report success rates and mean control steps for ACT and DP. The ACT and DP rows give the Origin baselines, and the final two columns weight all nine tasks equally.}
\noindent
\begin{tabularx}{\textwidth}{@{}l *{10}{>{\centering\arraybackslash}X}@{}}
\tabletoprule\arrayrulecolor{tablerulegray}
\textbf{Method}
& \multicolumn{2}{c}{\textbf{\scriptsize Beat Block Hammer}}
& \multicolumn{2}{c}{\textbf{\scriptsize Open Laptop}}
& \multicolumn{2}{c}{\textbf{\scriptsize Place Burger Fries}}
& \multicolumn{2}{c}{\textbf{\scriptsize Stack Bowls Three}}
& \multicolumn{2}{c}{\textbf{\scriptsize Stack Blocks Two}} \\
\cmidrule(lr){2-3} \cmidrule(lr){4-5} \cmidrule(lr){6-7} \cmidrule(lr){8-9} \cmidrule(lr){10-11}

& \makecell{\scriptsize success\\[-1.5pt]\scriptsize rate ($\uparrow$)}
& \makecell{\scriptsize avg\_step\\[-1.5pt]\scriptsize ($\downarrow$)}
& \makecell{\scriptsize success\\[-1.5pt]\scriptsize rate ($\uparrow$)}
& \makecell{\scriptsize avg\_step\\[-1.5pt]\scriptsize ($\downarrow$)}
& \makecell{\scriptsize success\\[-1.5pt]\scriptsize rate ($\uparrow$)}
& \makecell{\scriptsize avg\_step\\[-1.5pt]\scriptsize ($\downarrow$)}
& \makecell{\scriptsize success\\[-1.5pt]\scriptsize rate ($\uparrow$)}
& \makecell{\scriptsize avg\_step\\[-1.5pt]\scriptsize ($\downarrow$)}
& \makecell{\scriptsize success\\[-1.5pt]\scriptsize rate ($\uparrow$)}
& \makecell{\scriptsize avg\_step\\[-1.5pt]\scriptsize ($\downarrow$)} \\
\midrule

ACT      & \singledd{56\%} & \singledd{125} & \singledd{56\%} & \singledd{258} & \singledd{49\%} & \singledd{235} & \singledd{48\%} & \singledd{502} & \singledd{25\%} & \singledd{325} \\
ACT+Helix& \singledd{35\%} & \singledd{93} & \singledd{61\%} & \singledd{109} & \singledd{64\%} & \singledd{168} & \singledd{52\%} & \singledd{358} & \singledd{13\%} & \singledd{229} \\
ACT+DemoSpeedup
         & \singledd{40\%} & \singledd{91} & \singledd{59\%} & \singledd{112} & \singledd{45\%} & \singledd{167} & \singledd{41\%} & \singledd{376} & \singledd{17\%} & \singledd{251} \\
ACT+MTC  & \besttext{58\%} & \besttext{79} & \besttext{75\%} & \besttext{103} & \besttext{70\%} & \besttext{134} & \besttext{62\%} & \besttext{341} & \besttext{38\%} & \besttext{223} \\
\midrule
DP       & \singledd{42\%} & \singledd{121} & \singledd{49\%} & \singledd{258} & \singledd{72\%} & \singledd{242} & \textbf{63\%} & \singledd{476} & \singledd{7\%} & \singledd{327} \\
DP+Helix & \singledd{25\%} & \singledd{91} & \singledd{53\%} & \singledd{140} & \singledd{69\%} & \singledd{199} & \singledd{59\%} & \singledd{411} & \singledd{4\%} & \singledd{289} \\
DP+DemoSpeedup
         & \singledd{40\%} & \singledd{99} & \singledd{54\%} & \singledd{135} & \singledd{75\%} & \singledd{213} & \singledd{59\%} & \singledd{409} & \singledd{4\%} & \singledd{289} \\
DP+MTC   & \besttext{70\%} & \besttext{85} & \besttext{73\%} & \besttext{101} & \besttext{76\%} & \besttext{187} & \singledd{61\%} & \besttext{388} & \besttext{10\%} & \besttext{261} \\

\end{tabularx}

\vspace{3pt}

\noindent
\begin{tabularx}{\textwidth}{@{}l *{10}{>{\centering\arraybackslash}X}@{}}
\arrayrulecolor{black}\toprule[0.30pt]\arrayrulecolor{tablerulegray}
\textbf{Method}
& \multicolumn{2}{c}{\textbf{\scriptsize Push Cube}}
& \multicolumn{2}{c}{\textbf{\scriptsize Pick Cube}}
& \multicolumn{2}{c}{\textbf{\scriptsize Stack Cube}}
& \multicolumn{2}{c}{\textbf{\scriptsize Stack Pyramid}}
& \multicolumn{2}{c}{\textbf{\scriptsize Averaged (9 tasks)}} \\
\cmidrule(lr){2-3} \cmidrule(lr){4-5} \cmidrule(lr){6-7} \cmidrule(lr){8-9} \cmidrule(lr){10-11}

& \makecell{\scriptsize success\\[-1.5pt]\scriptsize rate ($\uparrow$)}
& \makecell{\scriptsize avg\_step\\[-1.5pt]\scriptsize ($\downarrow$)}
& \makecell{\scriptsize success\\[-1.5pt]\scriptsize rate ($\uparrow$)}
& \makecell{\scriptsize avg\_step\\[-1.5pt]\scriptsize ($\downarrow$)}
& \makecell{\scriptsize success\\[-1.5pt]\scriptsize rate ($\uparrow$)}
& \makecell{\scriptsize avg\_step\\[-1.5pt]\scriptsize ($\downarrow$)}
& \makecell{\scriptsize success\\[-1.5pt]\scriptsize rate ($\uparrow$)}
& \makecell{\scriptsize avg\_step\\[-1.5pt]\scriptsize ($\downarrow$)}
& \makecell{\scriptsize success\\[-1.5pt]\scriptsize rate ($\uparrow$)}
& \makecell{\scriptsize avg\_step\\[-1.5pt]\scriptsize ($\downarrow$)} \\
\midrule

ACT      & \textbf{100\%} & \singledd{73} & \singledd{56\%} & \singledd{91} & \singledd{16\%} & \singledd{115} & \singledd{6\%} & \singledd{192} & \singledd{45.8\%} & \singledd{212.9} \\
ACT+Helix& \textbf{100\%} & \singledd{50} & \singledd{53\%} & \singledd{63} & \singledd{16\%} & \singledd{84} & \singledd{3\%} & \singledd{170} & \singledd{44.1\%} & \singledd{147.1} \\
ACT+DemoSpeedup
         & \textbf{100\%} & \singledd{57} & \singledd{46\%} & \singledd{77} & \singledd{20\%} & \singledd{85} & \singledd{6\%} & \singledd{175} & \singledd{41.6\%} & \singledd{154.6} \\
ACT+MTC  & \besttext{100\%} & \besttext{39} & \besttext{60\%} & \besttext{46} & \besttext{25\%} & \besttext{63} & \besttext{10\%} & \besttext{152} & \besttext{55.3\%} & \besttext{131.1} \\
\midrule
DP       & \textbf{100\%} & \singledd{69} & \singledd{73\%} & \singledd{101} & \singledd{33\%} & \singledd{120} & \singledd{3\%} & \singledd{180} & \singledd{49.1\%} & \singledd{210.4} \\
DP+Helix & \textbf{100\%} & \singledd{52} & \singledd{93\%} & \singledd{62} & \singledd{33\%} & \singledd{105} & \singledd{10\%} & \singledd{173} & \singledd{49.6\%} & \singledd{169.1} \\
DP+DemoSpeedup
         & \singledd{96\%} & \singledd{65} & \singledd{80\%} & \singledd{73} & \singledd{36\%} & \singledd{98} & \singledd{3\%} & \singledd{169} & \singledd{49.7\%} & \singledd{172.2} \\
DP+MTC   & \besttext{100\%} & \besttext{41} & \besttext{100\%} & \besttext{52} & \besttext{53\%} & \besttext{75} & \besttext{26\%} & \besttext{118} & \besttext{63.2\%} & \besttext{145.3} \\

\tablebottomrule
\end{tabularx}

\label{tab:sim_results}

\par\vspace{8pt}
\begingroup
    \normalsize
    \centering
    \makeatletter
    \def\@captype{figure}
    \makeatother
    \includegraphics[width=\textwidth]{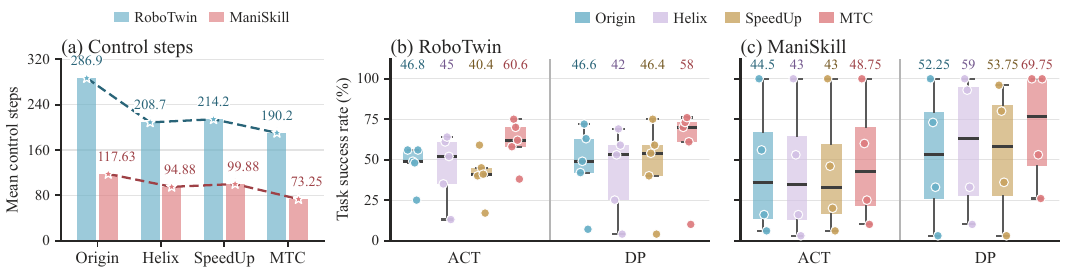}\par
    \setlength{\abovecaptionskip}{3pt}
    \nointerlineskip
    \caption{\textbf{Control steps and success rates in static simulation.} \textbf{(a)} Mean control steps from Table~\ref{tab:sim_results}, with equal weight for each task and backbone within each benchmark. \textbf{(b)} RoboTwin success rates. \textbf{(c)} ManiSkill success rates. Dots denote individual tasks, and the numbers give mean success rates. MTC uses the fewest control steps on average in both benchmarks.}
    \label{fig:static_results_summary}
    \vspace{-8pt}
\endgroup
\end{table*}

We assess whether policies trained with MTC can complete manipulation tasks in fewer control steps while maintaining task success. We begin with simulation benchmarks and then evaluate performance on two physical robot platforms.

\subsection{Experiment Setup}
\label{subsec:experiment_setup}
\textbf{Benchmarks.}
We evaluate MTC on nine static simulation tasks, two dynamic simulation tasks, and six real-world tasks.
RoboTwin~\cite{mu2025robotwin} provides Beat Block Hammer, Open Laptop, Place Burger Fries, Stack Bowls Three, and Stack Blocks Two.
ManiSkill~\cite{gu2023maniskill2} provides Push Cube, Pick Cube, Stack Cube, and Stack Pyramid.
The static tasks span different execution horizons and precision demands. We exclude settings with success rates too low for stable statistics.
The Leju simulator provides Moving-Target Grasping and Moving-Object Weighing.
We evaluate Bowl Stacking, Two-Tier Shelf Loading, and Pick from a Rotating Platform on a bimanual setup with Lumos FastUMI Touch arms~\cite{lumosfastumitouch} and record trial-level control-step counts. We evaluate Auto Part Loading, Tabletop Picking, and Part Inspection on the Leju KUAVO 4Pro humanoid robot~\cite{wu2025kuavoinspection}.
Table~\ref{tab:real_task_protocol} summarizes the manipulation stages and completion conditions for the six real-world tasks.
Fig.~\ref{fig:task_examples_sim} shows 11 tasks from ManiSkill, RoboTwin, and the Leju simulator.

\textbf{Expert demonstrations.}
MTC uses both the original demonstrations and accelerated supervision derived from the same episodes by temporal downsampling. We use a downsampling factor of $s=2$ for MTC in the static simulation experiments, retaining every other frame.

\textbf{Implementation details.}
We train the policies on a single NVIDIA GeForce RTX~4090 GPU.
The RoboTwin Origin configurations use batch sizes of 8 for ACT and 32 for DP.
Table~\ref{tab:mtc_settings} summarizes the settings for temporal downsampling, OT scoring, and Nash weighting.

\textbf{Baselines.}
We use \textbf{Action Chunking with Transformers~(ACT)}~\cite{zhao2023aloha} and \textbf{Diffusion Policy~(DP)}~\cite{chi2023diffusion} as backbones in static simulations. For each backbone, we compare \textbf{MTC} with three baselines.
\textbf{Origin} trains on the original demonstrations and corresponds to the ACT and DP rows in Table~\ref{tab:sim_results}.
\mbox{\textbf{DemoSpeedup}}~\cite{guo2025demospeedup} compresses demonstrations before training.
\textbf{Helix}~\cite{figure2025helix} denotes the Helix-style baseline that accelerates action execution at deployment.
All static configurations use single-camera observations and absolute actions.
The dynamic simulation experiments compare Origin and MTC using the same action representation and single-camera observations. The real-world results use \textbf{ACT} for the baseline.

\textbf{Evaluation metrics.}
In simulation, we report task success rates and mean control steps. The ratio of mean Origin steps to mean MTC steps measures control-step speedup.
We run 100 rollouts per seed in RoboTwin and the Leju simulator and 30 per seed in ManiSkill. In the dynamic tasks, the benchmark score reflects manipulation and completion time, and failed rollouts contribute 300 steps to the mean.
For each real-world task and method, we train three policies with independent seeds and run 30 evaluation trials per seed.

\begin{table*}[t]
\footnotesize
\setlength{\tabcolsep}{3.5pt}
\renewcommand{\arraystretch}{1.08}
\caption{\upshape\textbf{Real-world manipulation tasks.} We group the six tasks by robot platform and list the evaluation stages and success condition for each task.}
\label{tab:real_task_protocol}
\centering
\begin{tabularx}{\textwidth}{@{}l
    >{\raggedright\arraybackslash}p{.156\textwidth}
    >{\raggedright\arraybackslash}p{.281\textwidth}
    >{\raggedright\arraybackslash}X@{}}
\tabletoprule
\textbf{ID} & \textbf{Task name} & \textbf{Evaluation stages} & \textbf{Completion condition} \\
\midrule
\multicolumn{4}{@{}l}{\textit{Tasks 1--3 (Lumos FastUMI Touch)}} \\
\addlinespace[2pt]
Task~1 & Bowl Stacking
    & Locate, lift, place in storage, check stability
    & All four baskets remain stable after placement. \\
\addlinespace[2pt]
Task~2 & Two-Tier Shelf Loading
    & Lift, place, check stability
    & All four jars are correctly and stably placed on the shelf. \\
\addlinespace[2pt]
Task~3 & Pick from a Rotating Platform
    & Pick and transfer each of two objects
    & Both target objects are picked from the rotating platform. \\
\midrule
\multicolumn{4}{@{}l}{\textit{Tasks 4--6 (Leju KUAVO 4Pro)}} \\
\addlinespace[2pt]
Task~4 & Auto Part Loading
    & Grasp, transfer, seat
    & The part is moved from the source fixture and seated in the target fixture. \\
\addlinespace[2pt]
Task~5 & Tabletop Picking
    & Grasp, lift, hand off, place
    & The bottle moves from the tabletop to the conveyor via a bimanual handoff. \\
\addlinespace[2pt]
Task~6 & Part Inspection
    & Grasp, present, place
    & The target rings are presented for inspection and placed on the conveyor. \\
\tablebottomrule
\end{tabularx}
\end{table*}

\subsection{Simulation Experiments}
\subsubsection{Static Tasks}

Fig.~\ref{fig:static_results_summary} summarizes the static simulation results in Table~\ref{tab:sim_results}. MTC achieves the lowest mean control-step count on both benchmarks among the four compared methods. Relative to Origin, the mean drops from 286.9 to 190.2 steps on RoboTwin and from 117.63 to 73.25 steps on ManiSkill, averaging across both backbones within each benchmark. Panels~(b) and~(c) show that MTC achieves the highest mean success rate for each backbone on both benchmarks.

\subsubsection{Dynamic Tasks}
In the dynamic simulation tasks, target states evolve during execution. The policy must respond to moving objects and time constraints while coordinating the two arms across stages.
In Moving-Target Grasping, the left arm picks a moving object from the conveyor and places it in an intermediate tabletop region. The right arm transfers the object to the final target region. In Moving-Object Weighing, the right arm places a moving object on an elevated scale. The left arm transfers the weighed object to the target region.

\textbf{Benchmark score.}
The score allocates 40 points to each manipulation stage and 20 points to completion time. Each stage awards 30 points for successful placement and 10 points for correct orientation. The time component starts at 20 points and loses 2 points for each second beyond the deadline.

\begin{table}[h]
\footnotesize
\setlength{\tabcolsep}{3pt}
\renewcommand{\arraystretch}{1.04}
\caption{\upshape\textbf{Results on dynamic simulation tasks.} We compare Origin and MTC on two tasks in the Leju simulator. The score credits manipulation and completion time, and failed rollouts contribute 300 steps to the mean.}
\centering
\begin{tabularx}{\columnwidth}{@{}c l *{3}{>{\centering\arraybackslash}X}@{}}
\tabletoprule
\textbf{Task} & \textbf{Method}
& \makecell{\scriptsize score\\[-1pt]\scriptsize ($\uparrow$)}
& \makecell{\scriptsize success\\[-1pt]\scriptsize rate ($\uparrow$)}
& \makecell{\scriptsize avg step\\[-1pt]\scriptsize ($\downarrow$)} \\
\midrule
\raisebox{-4.88pt}[0pt][0pt]{\makecell{Moving-Target\\[-1pt]Grasping}} & Origin & \singledd{30} & \singledd{23\%} & \singledd{131.8} \\
 & MTC    & \besttext{51} & \besttext{35\%} & \besttext{82.3} \\
\midrule
\raisebox{-4.88pt}[0pt][0pt]{\makecell{Moving-Object\\[-1pt]Weighing}} & Origin & \singledd{41} & \singledd{56\%} & \singledd{142.1} \\
 & MTC    & \besttext{64} & \besttext{64\%} & \besttext{78.0} \\
\tablebottomrule
\end{tabularx}

\vspace{-6pt}
\label{tab:dynamic_results}
\end{table}

\textbf{Results.}
Table~\ref{tab:dynamic_results} reports results on dynamic simulation tasks. On Moving-Target Grasping, MTC reduces average control steps from 131.8 to 82.3, corresponding to a 1.60$\times$ control-step speedup. Success rate increases from 23\% to 35\%, and the benchmark score rises from 30 to 51. On Moving-Object Weighing, average control steps decrease from 142.1 to 78.0, yielding a 1.82$\times$ control-step. Success rate increases from 56\% to 64\%, while the score rises from 41 to 64.

\subsection{Real-World Experiments}
\begin{figure*}[t]
    \centering
    \includegraphics[width=1.0\textwidth]{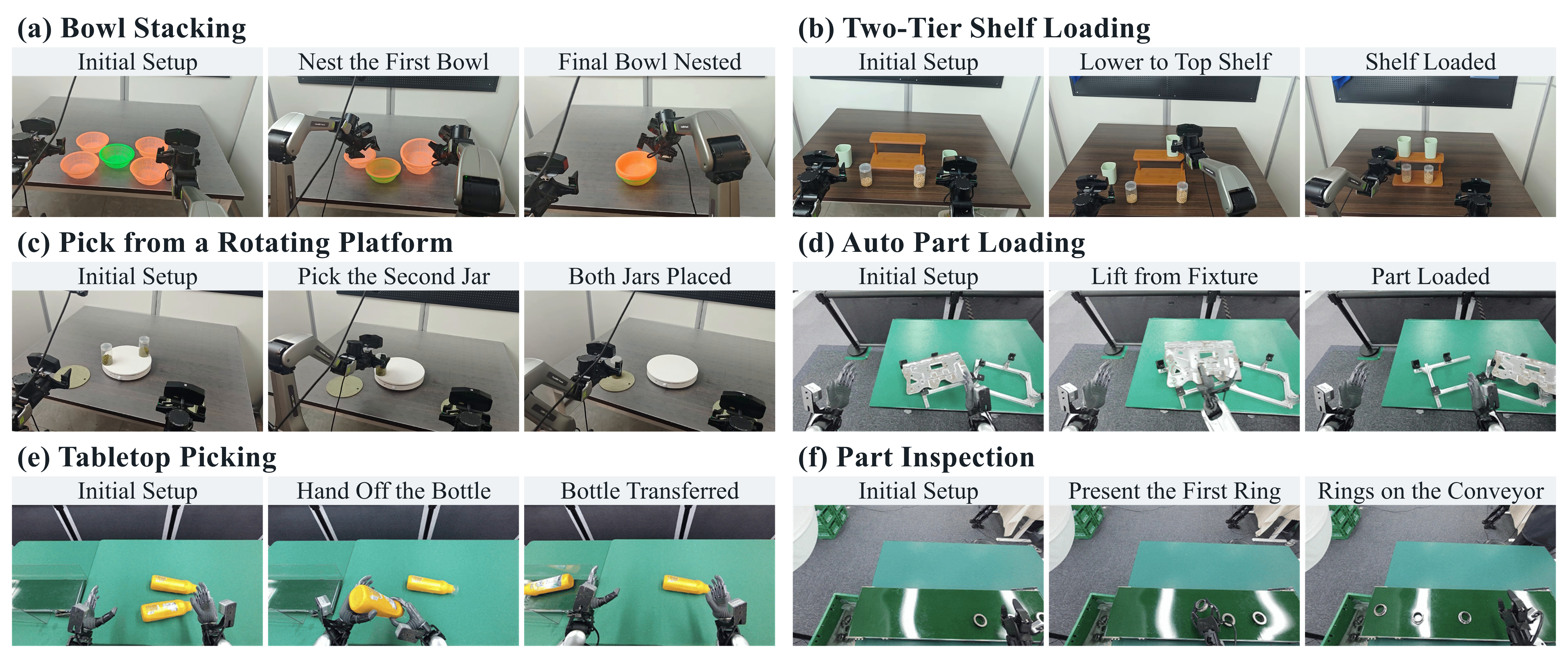}
    \vspace{-10pt}
    \caption{\textbf{Real-world task sequences.} Each panel shows the initial setup, an intermediate action, and the final state from left to right. Panels (a)--(c) use the Lumos FastUMI Touch setup, and panels (d)--(f) use the Leju KUAVO 4Pro.}
    \label{fig:real_world_examples}
    \vspace{-8pt}
\end{figure*}

We evaluate ACT and its MTC variant on six real-world manipulation tasks. The tasks range from precise contact operations to repeated pick-and-place actions. We measure success rates and task scores across all six tasks. Fig.~\ref{fig:real_world_examples} shows representative sequences from setup to completion.

\begin{table*}[t]
\footnotesize
\setlength{\tabcolsep}{1.4pt}
\renewcommand{\arraystretch}{1.08}
\caption{\upshape\textbf{Main real-world results.} We compare ACT and ACT with MTC across six tasks. Each task uses 30 trials per seed and method. We report the mean and standard deviation across three independent seeds and weight the tasks equally in the overall means.}
\label{tab:real_table}
\centering
\begin{tabular*}{\textwidth}{@{\extracolsep{\fill}}l *{12}{c} *{2}{w{c}{33pt}}@{}}
\tabletoprule
& \multicolumn{6}{c}{\textbf{Tasks 1--3}}
& \multicolumn{6}{c}{\textbf{Tasks 4--6}}
& \multicolumn{2}{c@{}}{\textbf{Overall}} \\
\cmidrule(lr){2-7} \cmidrule(lr){8-13} \cmidrule(lr){14-15}
\textbf{Method}
& \multicolumn{2}{c}{\makecell{\textbf{Bowl}\\\textbf{Stacking}}}
& \multicolumn{2}{c}{\makecell{\textbf{Two-Tier Shelf}\\\textbf{Loading}}}
& \multicolumn{2}{c}{\makecell{\textbf{Pick from a}\\\textbf{Rotating Platform}}}
& \multicolumn{2}{c}{\makecell{\textbf{Auto Part}\\\textbf{Loading}}}
& \multicolumn{2}{c}{\makecell{\textbf{Tabletop}\\\textbf{Picking}}}
& \multicolumn{2}{c}{\makecell{\textbf{Part}\\\textbf{Inspection}}}
& \multicolumn{2}{c@{}}{\makecell{\textbf{Mean}\\\textbf{(6 tasks)}}} \\
\cmidrule(lr){2-3} \cmidrule(lr){4-5} \cmidrule(lr){6-7} \cmidrule(lr){8-9} \cmidrule(lr){10-11} \cmidrule(lr){12-13} \cmidrule(lr){14-15}
& \multicolumn{1}{c}{\shortstack{\textbf{Success}\\\textbf{Rate (\%)}}} & \multicolumn{1}{c}{\shortstack{\textbf{Score}\\\textbf{(/100)}}}
& \multicolumn{1}{c}{\shortstack{\textbf{Success}\\\textbf{Rate (\%)}}} & \multicolumn{1}{c}{\shortstack{\textbf{Score}\\\textbf{(/100)}}}
& \multicolumn{1}{c}{\shortstack{\textbf{Success}\\\textbf{Rate (\%)}}} & \multicolumn{1}{c}{\shortstack{\textbf{Score}\\\textbf{(/100)}}}
& \multicolumn{1}{c}{\shortstack{\textbf{Success}\\\textbf{Rate (\%)}}} & \multicolumn{1}{c}{\shortstack{\textbf{Score}\\\textbf{(/100)}}}
& \multicolumn{1}{c}{\shortstack{\textbf{Success}\\\textbf{Rate (\%)}}} & \multicolumn{1}{c}{\shortstack{\textbf{Score}\\\textbf{(/100)}}}
& \multicolumn{1}{c}{\shortstack{\textbf{Success}\\\textbf{Rate (\%)}}} & \multicolumn{1}{c}{\shortstack{\textbf{Score}\\\textbf{(/100)}}}
& \multicolumn{1}{c}{\shortstack{\textbf{Success}\\\textbf{Rate (\%)}}} & \multicolumn{1}{c}{\shortstack{\textbf{Score}\\\textbf{(/100)}}} \\
\midrule
ACT & 60\tablestd{2} & 81\tablestd{1} & 50\tablestd{1} & 82\tablestd{2} & 70\tablestd{4} & 80\tablestd{3} & 61\tablestd{1} & 48\tablestd{3} & 75\tablestd{2} & 52\tablestd{2} & 53\tablestd{1} & 44\tablestd{1} & 62 & 65 \\
MTC & 60\tablestd{2} & \best{89\tablestd{1}} & \best{60\tablestd{2}} & \best{88\tablestd{1}} & \best{80\tablestd{2}} & \best{85\tablestd{3}} & \best{73\tablestd{1}} & \best{50\tablestd{3}} & \best{82\tablestd{2}} & \best{60\tablestd{1}} & \best{62\tablestd{3}} & \best{49\tablestd{4}} & \best{70} & \best{70} \\
\tablebottomrule
\end{tabular*}
\vspace{-6pt}
\end{table*}

\textbf{Trial scoring.}
The scoring rules for Tasks 1--3 award partial credit for the manipulation stages in Table~\ref{tab:real_task_protocol}. Tasks 4--6 share a 100-point scoring rule. For task $j$ with $H_j$ scored event types and $N_j$ trials for a given seed, the seed-level mean score is
\begin{equation}
S_j = \frac{1}{N_j}\sum_{n=1}^{N_j}
\left[\sum_{h=1}^{H_j} w_{j,h} m_{j,h}^{(n)}
      + B_j^{(n)} - P_j^{(n)}\right]_{0}^{100},
\label{eq:real_task_score}
\end{equation}
where $m_{j,h}^{(n)}$ counts credited events of type $h$ in trial $n$, and $w_{j,h}$ is the number of points per event. The terms $B_j^{(n)}$ and $P_j^{(n)}$ denote bonuses and penalties, respectively. The brackets clip the trial score to $[0,100]$.

In Pick from a Rotating Platform, each object picked earns 50 points. For Two-Tier Shelf Loading, lifting, correct placement, and stability earn 6, 10, and 2.75 points per jar, respectively. The bonuses award up to 10 points for step efficiency and 15 points for first-pass performance. For Bowl Stacking, lifting, placement, and stability earn 3, 5, and 2 points per basket, respectively. Accurate grasp and placement localization add 4 and 8 points per basket, respectively. The step bonus is capped at 12 points, and retries cost 2 points each, up to 10 points.

Table~\ref{tab:real_table} compares MTC with ACT on six real-world tasks. With equal weight per task, MTC raises the mean success rate from 61.5\% to 69.5\%, a gain of 8.0 percentage points. Mean score rises from 64.5 to 70.2.

\subsubsection{Task Performance}
MTC improves success on five tasks and mean scores on all six. Auto Part Loading shows the largest success gain, from 61\% to 73\%. Pick from a Rotating Platform and Two-Tier Shelf Loading each gain 10 percentage points. The largest score gains occur on Tabletop Picking ($52\pm2$ to $60\pm1$) and Bowl Stacking ($81\pm1$ to $89\pm1$).

\begin{figure}[!t]
    \centering
    \includegraphics[width=\columnwidth]{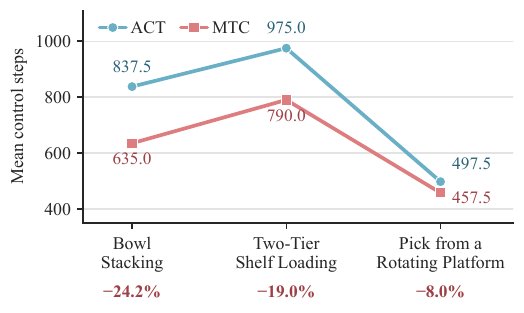}\par
    \setlength{\abovecaptionskip}{4pt}
    \caption{\textbf{Control-step savings on the Lumos FastUMI Touch setup.} Each point averages ten logged trials per task and method. MTC uses fewer steps on all three tasks, with the largest reduction on Bowl Stacking (24.2\%).}
    \label{fig:real_world_control_steps}
    \vspace{-6pt}
\end{figure}

In Auto Part Loading, the gripper must align the part with the target fixture before seating it. In Tabletop Picking, the receiving gripper must secure the bottle during handoff before moving it to the conveyor. The original demonstrations provide fine-grained action targets for these transitions. Higher success rates on both tasks are consistent with MTC retaining fine control while learning from downsampled demonstrations.

\subsubsection{Control-Step Counts}
Fig.~\ref{fig:real_world_control_steps} reports mean control steps over all ten logged trials per task and method on Tasks 1--3.
Across the three tasks, MTC reduces mean control steps from 770.0 to 627.5, down 18.5\%.
Step counts fall by 24.2\% on Bowl Stacking, 19.0\% on Two-Tier Shelf Loading, and 8.0\% on Pick from a Rotating Platform.
Bowl Stacking and Two-Tier Shelf Loading each require four placements and have the longest ACT rollouts.
Together, they account for 90.6\% of the total steps saved.
The mean step count also falls on each task when computed over successful trials alone.
On Bowl Stacking, both methods complete six of ten logged trials. Among successful trials, the mean falls from 862.5 steps with ACT to 641.7 with MTC.

\subsection{Ablation Analysis}
Table~\ref{tab:ablation_results_2} lists nine-task MTC reference means alongside the ablation variants. The comparisons below use the original MTC ablation entries, $55\%\pm2$ for ACT and $63\%\pm2$ for DP. Both \emph{w/o ADF} and \emph{w/o COC} use original and accelerated demonstrations. The former omits filtering. The latter uses fixed loss weights. The remaining variants train on accelerated demonstrations alone, with or without ADF.

Fixed-weight mixing has the lowest success rates, at 12\% on ACT and 14\% on DP. Its rates are 43 and 49 percentage points below the corresponding MTC ablation means. Both accelerated-only variants also outperform fixed-weight mixing, reaching 21--30\% on ACT and 27--31\% on DP.

The \emph{w/o ADF} variant also uses both demonstration sources. It retains COC and reaches 47\% on ACT and 57\% on DP. The gap between the two dual-source variants shows that using both sources alone does not guarantee higher success rates. COC recomputes the loss weights from both gradients at each batch, so their contributions to the shared update can adapt as the gradients change in direction or magnitude.

Filtering-related differences are smaller and vary with the training configuration. Among the dual-source ablation entries, mean success is 8 percentage points higher for MTC than for \emph{w/o ADF} on ACT and 6 points higher on DP. The mean success rate in the \emph{Accelerated only with ADF} column exceeds that in \emph{Accelerated only without ADF} by 9 percentage points on ACT and 4 points on DP.

The original MTC entries exceed \emph{Accelerated only with ADF} by 25 percentage points in mean success rate on ACT and 32 points on DP. The two configurations differ in their use of original demonstrations and in adaptive gradient coordination.

\begin{table}[t]
\footnotesize
\setlength{\tabcolsep}{2pt}
\renewcommand{\arraystretch}{1.04}
\caption{\upshape\textbf{Ablation of ADF and COC.} We report mean success rates and standard deviations for ACT and DP.}
\centering
\begin{tabularx}{\columnwidth}{@{}l
    >{\hsize=.85\hsize\linewidth=\hsize}H
    >{\hsize=.85\hsize\linewidth=\hsize}H
    >{\hsize=1.10\hsize\linewidth=\hsize}H
    *{2}{>{\hsize=1.10\hsize\linewidth=\hsize}H}@{}}
\tabletoprule
\textbf{Backbone}
& {\scriptsize\bfseries\makecell{MTC}}
& {\scriptsize\bfseries\makecell{w/o\\ADF}}
& {\scriptsize\bfseries\makecell{w/o COC\\(fixed-weight\\mixing)}}
& {\scriptsize\bfseries\makecell{Accelerated\\only\\with ADF}}
& {\scriptsize\bfseries\makecell{Accelerated\\only\\without ADF}} \\
\midrule
ACT
& \best{55\%\tablestd{2}}
& \singledd{47\%\tablestd{1}}
& \singledd{12\%\tablestd{1}}
& \singledd{30\%\tablestd{2}}
& \singledd{21\%\tablestd{1}} \\
DP
& \best{63\%\tablestd{2}}
& \singledd{57\%\tablestd{3}}
& \singledd{14\%\tablestd{1}}
& \singledd{31\%\tablestd{1}}
& \singledd{27\%\tablestd{2}} \\
\tablebottomrule
\end{tabularx}

\vspace{-10pt}
\label{tab:ablation_results_2}
\end{table}

\begin{table}[t]
\footnotesize
\setlength{\tabcolsep}{2pt}
\renewcommand{\arraystretch}{1.12}
\caption{\upshape\textbf{Static-task speedup by backbone.} Mean speedup averages the nine task-wise ratios. The step-mean ratio divides the mean Origin step count by the mean MTC step count.}
\label{tab:analysis_summary}
\centering
\begin{tabularx}{\columnwidth}{@{}l *{6}{H}@{}}
\tabletoprule
\textbf{Backbone}
& {\scriptsize\makecell{Origin\\success}}
& {\scriptsize\makecell{MTC\\success}}
& {\scriptsize\makecell{Origin\\steps}}
& {\scriptsize\makecell{MTC\\steps}}
& {\scriptsize\makecell{Mean\\speedup}}
& {\scriptsize\makecell{Step-mean\\ratio}} \\
\midrule
ACT
& \singledd{45.8\%}
& \best{55.3\%}
& \singledd{212.9}
& \best{131.1}
& \singledd{1.75$\times$}
& \singledd{1.62$\times$} \\
DP
& \singledd{49.1\%}
& \best{63.2\%}
& \singledd{210.4}
& \best{145.3}
& \singledd{1.61$\times$}
& \singledd{1.45$\times$} \\
\tablebottomrule
\end{tabularx}

\vspace{-6pt}
\end{table}

\begin{figure}[t]
    \centering
    \includegraphics[width=\columnwidth]{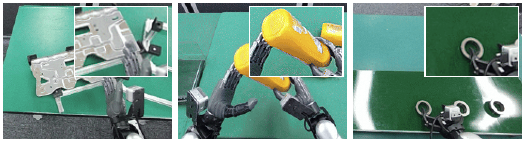}\par
    \setlength{\abovecaptionskip}{5pt}
    \caption{\textbf{Grasp failures on the real robot.} From left to right, the panels show an offset grasp in Auto Part Loading, bottle rotation during the Tabletop Picking handoff, and an off-center approach in Part Inspection. Insets highlight the gripper--object contact regions.}
    \label{fig:failure_analysis}
    \vspace{-7pt}
\end{figure}

\subsection{Analysis and Qualitative Study}
We examine how gains in success rate and control-step efficiency vary across the static simulation tasks.

\subsubsection*{Static-Task Efficiency}
Table~\ref{tab:analysis_summary} summarizes the nine static tasks for each backbone. Relative to Origin, MTC raises mean success from 45.8\% to 55.3\% for ACT and from 49.1\% to 63.2\% for DP. Mean steps fall from 212.9 to 131.1 for ACT and from 210.4 to 145.3 for DP, giving ratios of 1.62$\times$ and 1.45$\times$, respectively. Averaging the task-wise speedups gives 1.75$\times$ for ACT and 1.61$\times$ for DP. The task-wise mean weights each ratio equally. The ratio of mean steps summarizes the overall step reduction across an equal mix of tasks.

In Table~\ref{tab:sim_results}, MTC reduces mean steps in all 18 task--backbone combinations across the two static benchmarks. Success rates rise in 15 combinations and remain unchanged in two. On Push Cube, success stays at 100\% for both backbones, while MTC saves 34 steps with ACT and 28 steps with DP. On Open Laptop, MTC both raises success by 19--24 points and cuts the mean step count from 258 to approximately 100 on each backbone. Stack Bowls Three with DP is the only case with a lower success rate under MTC. The success rate decreases from 63\% to 61\% as the mean step count falls from 476 to 388. Stack Pyramid also remains challenging, with success rates of 10\% for ACT and 26\% for DP under MTC.

\subsection{Real-World Failure Analysis}
Fig.~\ref{fig:failure_analysis} illustrates three failures during lift, handoff, and grasp approach. In Auto Part Loading, an offset grasp near the edge of the metal part can let it tilt as the gripper takes its weight from the fixture. Before lift-off, the fixture constrains the part and can mask the effect of the offset. In Tabletop Picking, the bottle changes orientation during the bimanual handoff. Rotation along its curved surface can shift the contact points, so the receiving hand must secure the bottle before the first hand releases it. A brief overlap between the two grasps gives the receiving hand time to adjust its grip while the first hand still supports the bottle. In Part Inspection, the gripper approaches the target ring off-center, and the fingertips can close beside it. A small lateral correction before closure can center the ring between the fingertips. Under uniform downsampling, a brief correction can fall between two retained samples. The downsampled trajectory can therefore guide the gripper to the target region and still omit the adjustment needed at contact. Retaining the original demonstrations supplies intermediate action targets for precise contact alongside the coarser targets that encourage faster execution.

\section{Conclusion}
In this work, we presented Multi-Timescale Coordination, a training framework for accelerating the execution of imitation-learned visuomotor policies. Rather than replacing original demonstrations with downsampled trajectories, MTC uses them as complementary sources of temporal supervision. Accelerated Demonstration Filtering selects reliable downsampled trajectories, while Competing Objective Coordination adaptively combines the corresponding imitation objectives through Nash-bargaining-based gradient weighting. Extensive experiments across static and dynamic simulation tasks with visuomotor policies, together with six real-world manipulation tasks, demonstrate that MTC reduces control steps while maintaining or improving task success.

\bibliographystyle{IEEEtran}
\bibliography{refs.bib}

\end{document}